\documentclass[10pt,twocolumn,letterpaper]{article}

\usepackage[pagenumbers]{cvpr} %
\usepackage{colortbl}

\usepackage{multirow}
\usepackage{tcolorbox}
\usepackage{needspace}
\usepackage{pifont} %

\definecolor{cvprblue}{rgb}{0.21,0.49,0.74}
\usepackage[pagebackref,breaklinks,colorlinks,allcolors=cvprblue]{hyperref}

\def\confName{CVPR}
\def\confYear{2027}

\title{Scene-to-Scene Translation in 3D with Video Generative Priors}

\author{
Yuheng Liu$^{1}$ \quad Xinke Li$^{2,\dagger}$ \quad Lingxiao Li$^{3}$ \quad Ning Yu$^{3}$\\[2pt]
Xiaohui Xie$^{1}$ \quad Paul Debevec$^{3}$ \quad Roshni Cooper$^{3}$ \quad Yiwei Zhao$^{3,\dagger}$\\[8pt]
{ $^{1}$UC Irvine \qquad $^{2}$City University of Hong Kong \qquad $^{3}$Netflix}
}

\begin{document}
\twocolumn[{%
    \renewcommand\twocolumn[1][]{#1}%
    \maketitle
    \begingroup
        \centering
        \includegraphics[width=0.9\textwidth]{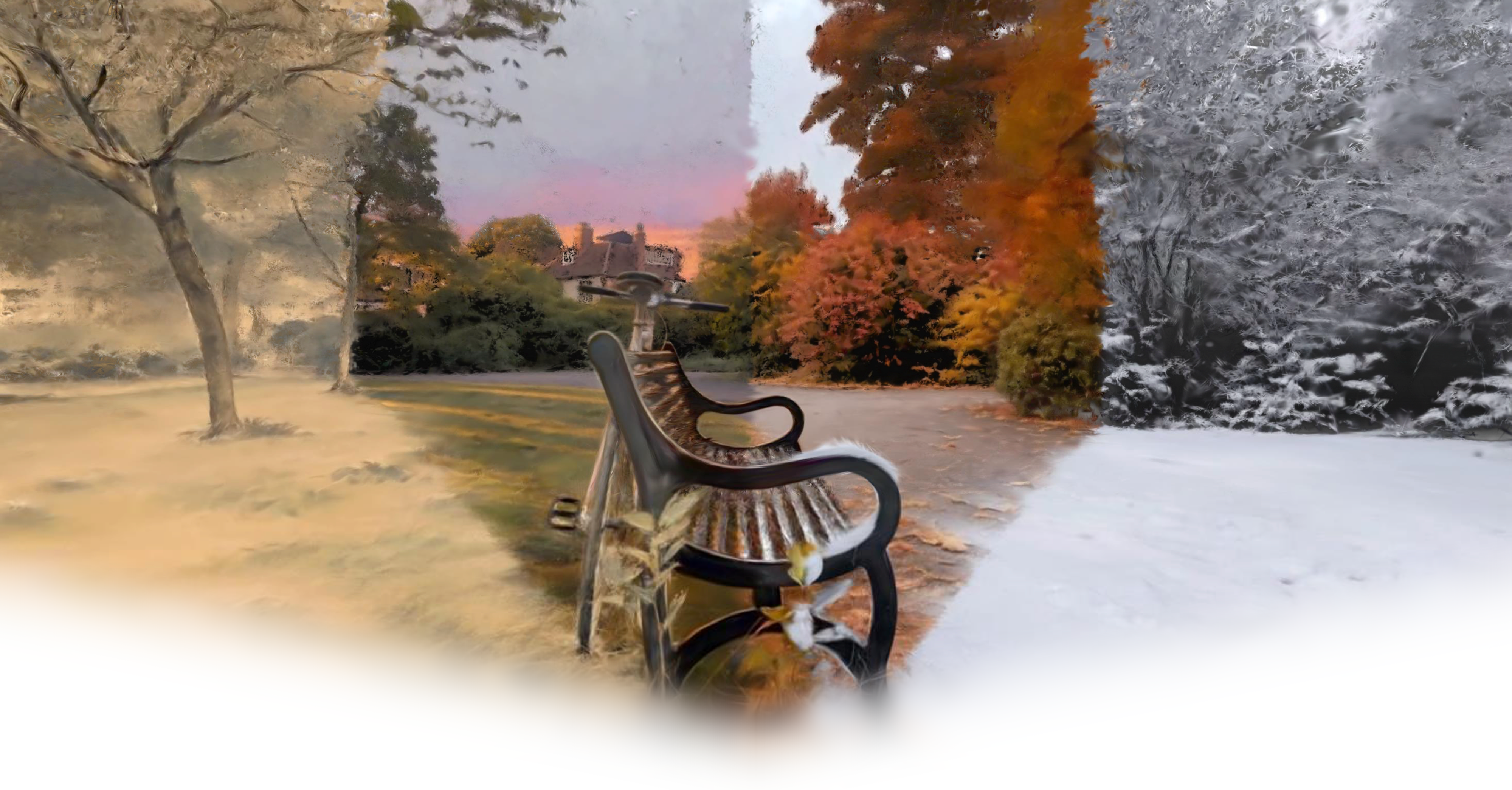}
        \captionof{figure}{\textbf{Scene-to-Scene Translation in 3D.} S2S3D translates a single 3D Gaussian scene into four versions with artistic stylization, sunset lighting, autumn, and winter. The four results are shown from left to right, all rendered from the same viewpoint.}
        \label{fig:teaser}
        \vspace{2em}%
    \endgroup
}]
\begingroup
    \renewcommand{\thefootnote}{\fnsymbol{footnote}}
    \footnotetext[2]{Equal corresponding authors.}
\endgroup
\begin{abstract}
Scene-to-scene translation seeks to alter a 3D scene's appearance consistently across viewpoints, yet collecting paired multi-view editing data at scale remains a bottleneck. We present \textbf{S2S3D}, a unified framework that pairs an image editor for editing sparse anchor views with a shared video generative prior for multi-view propagation. Our key insight is that fitting edited anchors to a decolorized Gaussian scene casts multi-view propagation as geometry-conditioned video completion, enabling us to fine-tune the video prior only on unedited videos. Throughout generation, the Gaussian scene serves as an evolving spatial memory: with geometry fixed, it accumulates generated appearance across clips and renders updated views to condition subsequent clips. Finally, joint geometry and appearance fitting consolidates the generated video into a renderable scene. Without task-specific retraining, S2S3D matches specialized methods across artistic stylization, interior redesign, environmental changes, and lighting modification. 
\end{abstract}
    
\section{Introduction}
\label{sec:intro}

\begin{figure*}[t]
    \begin{minipage}[t]{\columnwidth}
        \vspace{0pt}
        \centering
        \includegraphics[width=0.9\linewidth]{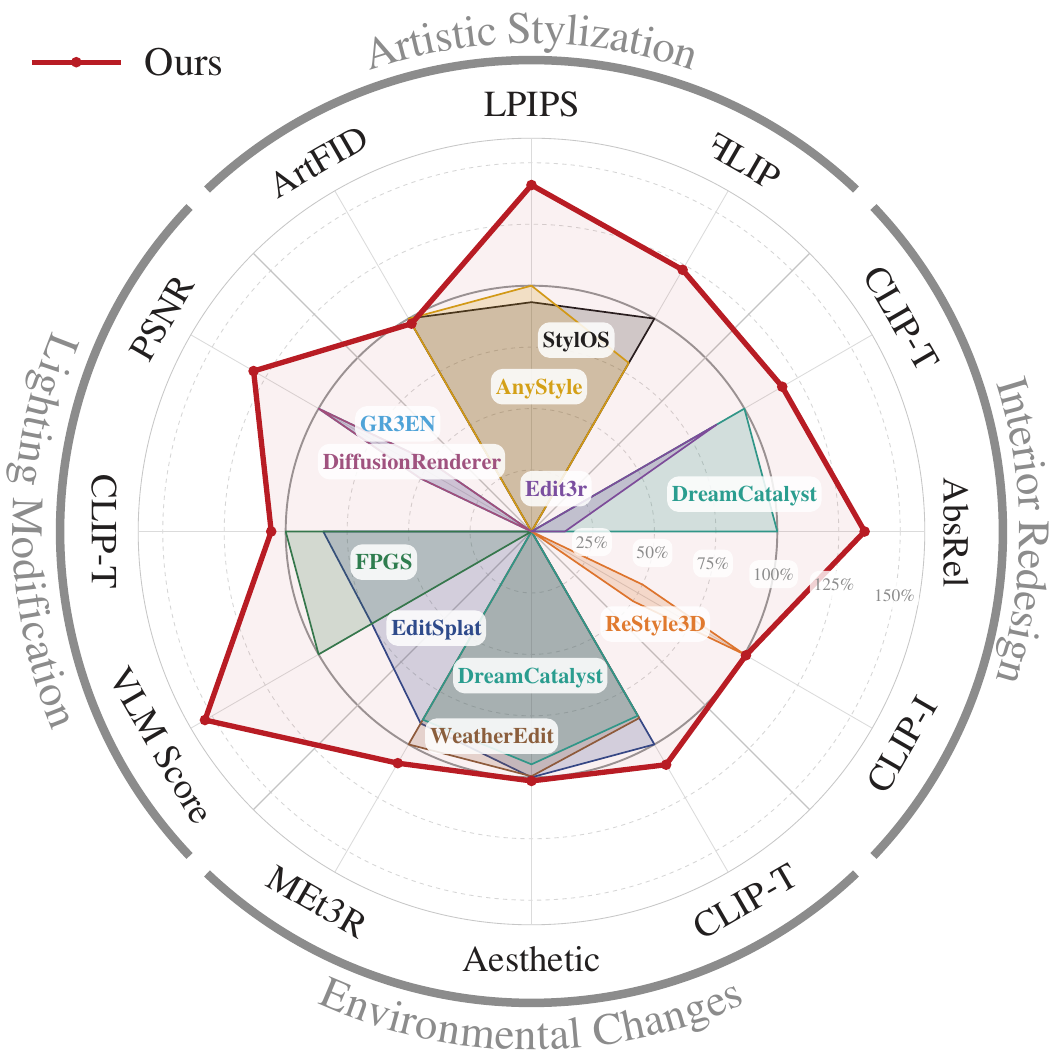}
        \caption{\textbf{Quantitative Comparison Across Four Tasks.} The red outline shows S2S3D, which outperforms specialized baselines on most reported metrics using the same video model across tasks.}
        \label{fig:task_radar}
    \end{minipage}\hfill
    \begin{minipage}[t]{\columnwidth}
        \vspace{0pt}
        \centering
        \includegraphics[width=0.9\linewidth]{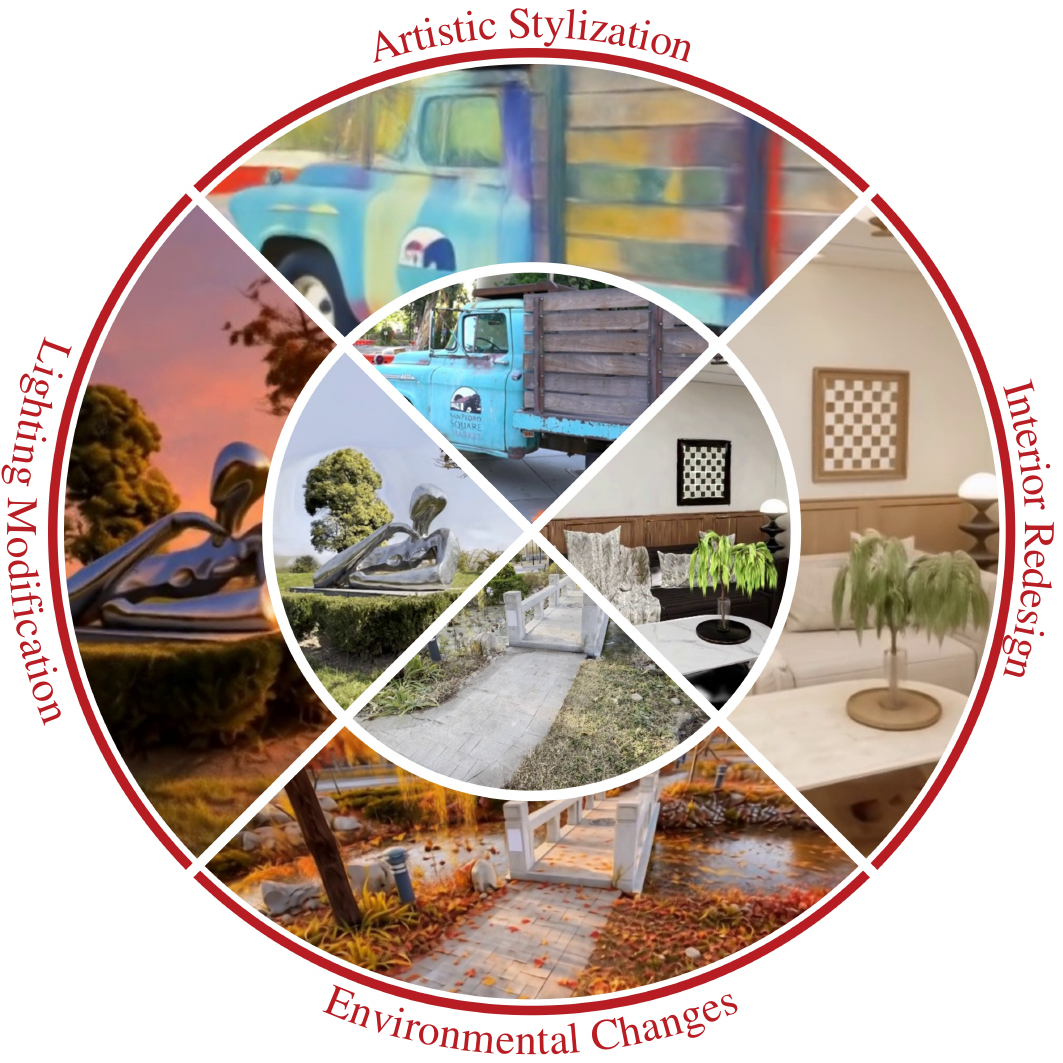}
        \caption{\textbf{Four Scene-to-Scene Translation Tasks.}
        The inner circle shows the source scenes, and the outer ring shows the corresponding scenes translated by S2S3D.}
        \label{fig:task_wheel}
    \end{minipage}
\end{figure*}

3D Gaussian Splatting (3DGS)~\cite{kerbl2023gaussians} enables realistic scene reconstruction and real-time novel-view rendering. Beyond reproducing a captured scene, users often want to edit it to express creative intentions or diversify the captured environment, such as redesigning a room for interior visualization, altering outdoor weather and illumination, or transferring an artistic style as shown in Figs.~\ref{fig:teaser} and~\ref{fig:task_wheel}. We formulate these problems as \emph{scene-to-scene translation} in 3D: given a source 3D Gaussian scene and a text instruction or reference images, the goal is to produce a renderable 3D scene that reflects the target changes consistently across viewpoints. 

Prior work includes both task-specific and general-purpose 3D editing. Specialized methods work well for artistic stylization~\cite{liu2024stylegaussian,liu2026stylos,kaleta2026anystyle,wynn2025morpheus}, photorealistic appearance transfer and interior redesign~\cite{rw_regs,rw_fpgs,zhu2025restyle3d}, weather simulation~\cite{qian2026weatheredit,rw_weathercity,rw_letitsnow}, or relighting~\cite{liang2024gsir,xing2026gr3en,rw_luxremix}, but focus on specific tasks. General-purpose editors can lift 2D editing priors into 3D through multi-view optimization or score distillation~\cite{kim2025dreamcatalyst,chen2024proedit,wu2024gaussctrl,lee2025editsplat,chen2024dge,zhang2026vdfe}. 
However, inconsistencies across edited views can complicate fitting a coherent 3D scene.
Feed-forward editors such as Edit3r and Omni-3DEdit predict 3D edits in a single pass~\cite{liu2026edit3r,rw_omni3dedit}, yet rely on synthetic editing supervision that limits generalization across diverse domains. 
Training a unified 3D translator with direct editing supervision would require paired multi-view observations of real scenes before and after diverse edits, which are difficult to collect at scale~\cite{rw_rl3dedit}.

We address this data bottleneck by separating \emph{what} to change from \emph{how} to propagate it across viewpoints.
Modern 2D image editors~\cite{brooks2023instructpix2pix,wu2025qwenimage} can follow user instructions to change style, materials, or lighting, but cross-view inconsistency remains an open problem and they can only maintain reasonable consistency across a few sparse views. 
To extend these sparse edits across the scene, we first decolorize the source 3DGS and fit its appearance to the edited anchors.
The resulting partially colored scene retains the source geometry, turning edit propagation into a geometry-conditioned view-completion problem.
Building on video generative priors~\cite{wan2025wan} and their applications to view synthesis~\cite{yu2024viewcrafter}, reconstruction~\cite{liu2024reconx}, and rendering~\cite{liang2025diffusionrenderer}, we fine-tune a video model for this task on unedited real-world videos. During training, sparse unedited frames initialize the Gaussian appearance, and the original video supervises completion. At test time, the same model propagates the target appearance from edited anchors across viewpoints.

\begin{figure*}[t]
    \centering
    \includegraphics[width=\textwidth]{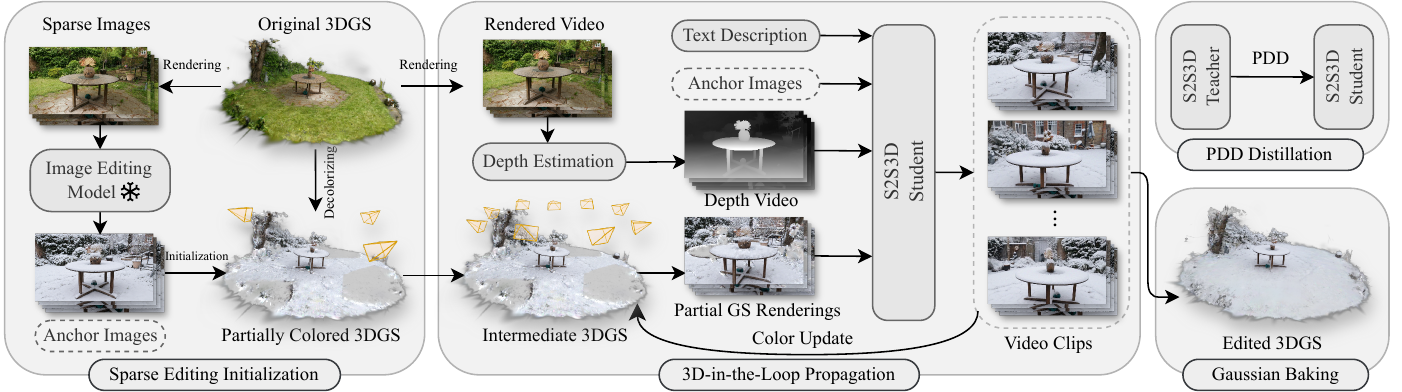}
    \caption{\textbf{Overview of S2S3D.}
    We jointly edit sparse anchor views to initialize a decolorized 3DGS scene. A geometry-conditioned video model, fine-tuned on unedited videos and accelerated via parallel decoding distillation (PDD), propagates the edit across viewpoints with the 3D scene in the loop. Finally, we jointly fit Gaussian geometry and appearance to the completed video to obtain the target 3DGS.}
    \label{fig:method_overview}
\end{figure*}

Following this insight, we present S2S3D, a unified framework for 3D scene-to-scene translation (Fig.~\ref{fig:method_overview}). First, we jointly edit a few sparse anchor views and use them to initialize the appearance of a decolorized 3DGS.
Next, a video model fine-tuned only on unedited videos generates the target appearance clip by clip along camera trajectories.
During this multi-clip propagation, we keep the 3D geometry fixed and use the intermediate 3DGS for in-the-loop guidance: after generating each clip, we update the Gaussian colors and re-render the scene to guide the next clip. 
After the full video is generated, keeping the source geometry fixed can limit how well the 3DGS fits new details such as snow or brushstrokes.
We therefore unlock both geometry and color parameters to jointly bake the completed video into the final 3DGS scene.
We also use parallel decoding distillation to accelerate video generation.

We evaluate S2S3D on artistic stylization, interior redesign, environmental changes, and lighting modification. Using the same video model across tasks, S2S3D matches or outperforms task-specific baselines on most metrics (Fig.~\ref{fig:task_radar}). Our contributions are:
\begin{itemize}
    \item We frame 3D scene translation by separating sparse 2D editing from geometry-conditioned video propagation on decolorized 3DGS.
    \item We show that a single video model fine-tuned only on unedited real videos propagates style, material, weather, and lighting edits without paired 3D editing supervision.
    \item We design S2S3D to use fixed 3D geometry for in-the-loop guidance during clip generation, then unlock geometry to bake sharp, view-consistent 3D scenes.
\end{itemize}

\begin{figure*}[t]
\centering
    \includegraphics[width=\textwidth]{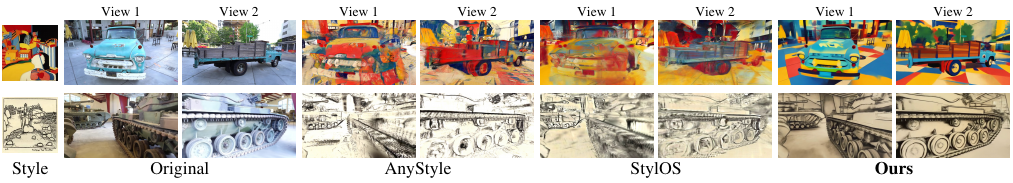}
    \captionof{figure}{\textbf{Artistic Stylization.}
    Each row shows a reference style, two views of the source scene, and the corresponding renderings from AnyStyle~\cite{kaleta2026anystyle}, Stylos~\cite{liu2026stylos}, and S2S3D. S2S3D transfers the reference colors and textures while preserving details.}
    \label{fig:artistic_main}
\par\medskip
\begin{minipage}[t]{\columnwidth}
        \centering
        \includegraphics[width=\linewidth]{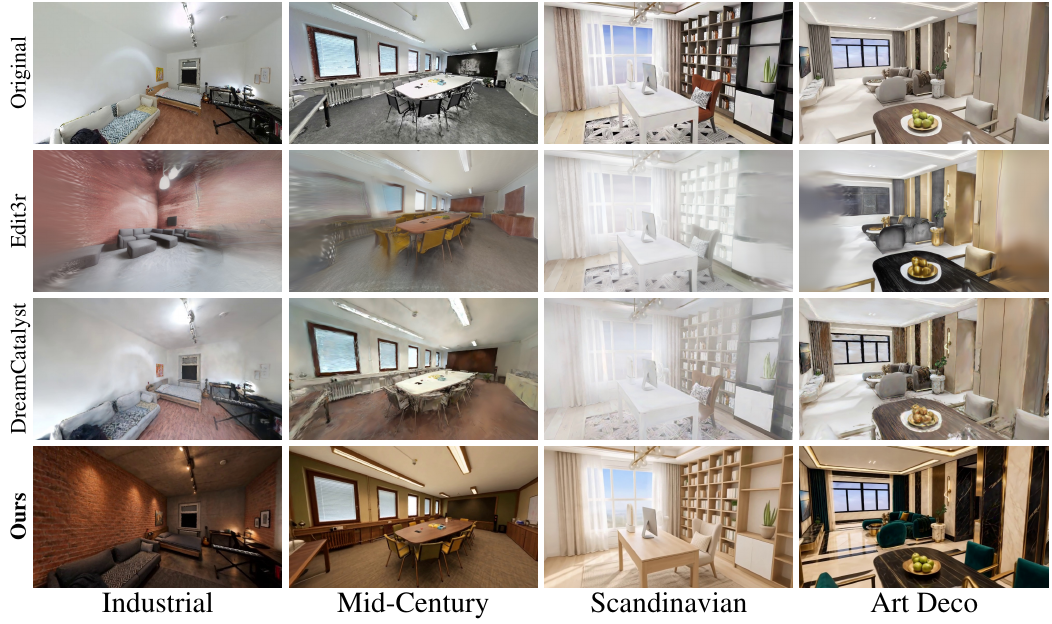}
        \captionof{figure}{\textbf{Text-Guided Interior Redesign.}
        We compare S2S3D with Edit3r~\cite{liu2026edit3r} and DreamCatalyst~\cite{kim2025dreamcatalyst}. S2S3D follows the target styles while preserving room layouts.}
        \label{fig:interior_redesign_text}
    \end{minipage}\hfill
    \begin{minipage}[t]{\columnwidth}
        \centering
        \includegraphics[width=\linewidth]{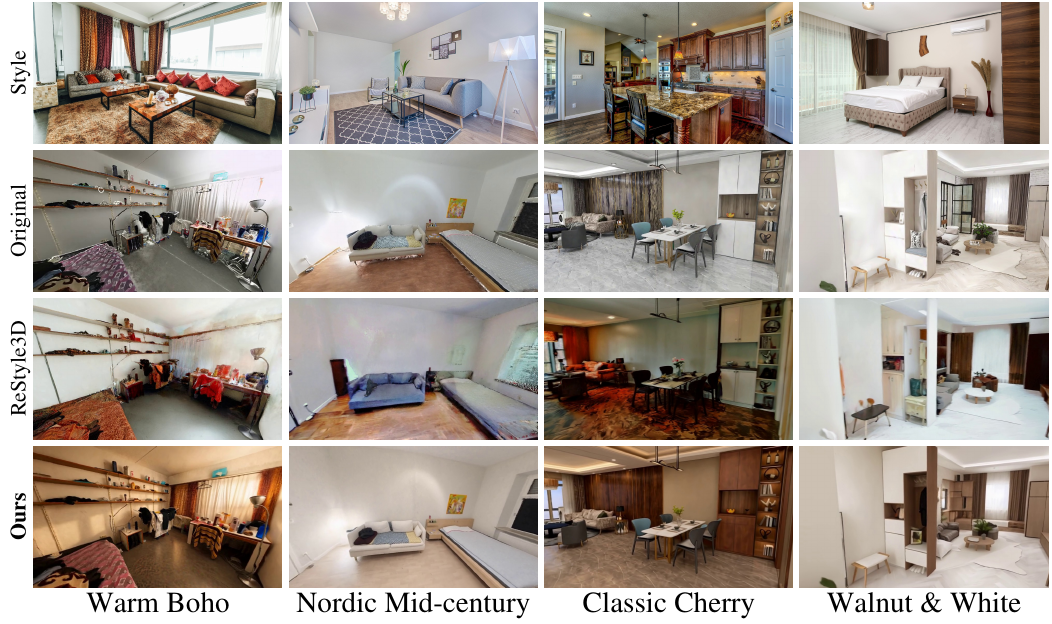}
        \captionof{figure}{\textbf{Reference-Image-Guided Interior Redesign.}
        We compare S2S3D with ReStyle3D~\cite{zhu2025restyle3d}. S2S3D transfers the reference appearance while preserving room layouts.}
        \label{fig:interior_redesign_image}
    \end{minipage}
\end{figure*}

\begin{figure*}[t]
\begin{minipage}[t]{\columnwidth}
        \centering
        \includegraphics[trim=0bp 0bp 252.2835bp 0bp,clip,width=\linewidth]{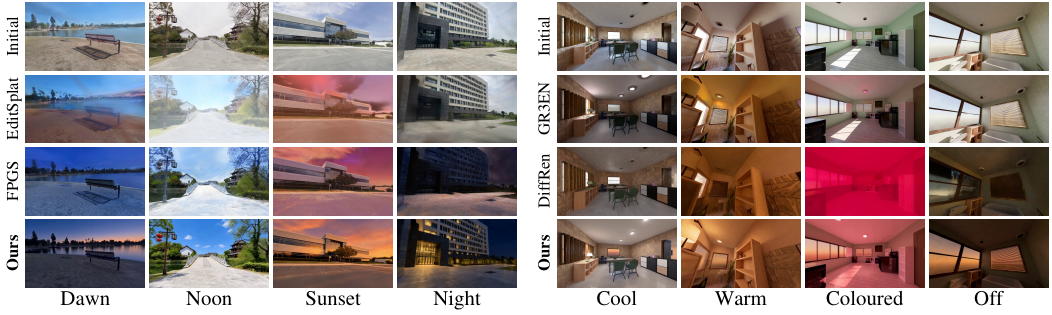}
        \captionof{figure}{\textbf{Outdoor Lighting Modification.}
        We compare S2S3D with EditSplat~\cite{lee2025editsplat} and FPGS~\cite{rw_fpgs} under dawn, noon, sunset, and night.}
        \label{fig:lighting_modification_outdoor}
    \end{minipage}\hfill
    \begin{minipage}[t]{\columnwidth}
        \centering
        \includegraphics[trim=252.2835bp 0bp 0bp 0bp,clip,width=\linewidth]{images/d_light_figure.pdf}
        \captionof{figure}{\textbf{Indoor Lighting Modification.}
        We compare S2S3D with GR3EN~\cite{xing2026gr3en} and DiffusionRenderer (DiffRen)~\cite{liang2025diffusionrenderer} under four target lighting states.}
        \label{fig:lighting_modification_indoor}
    \end{minipage}
\end{figure*}

\section{Related Work}
\label{sec:related}

\noindent\textbf{Gaussian Scene Appearance Control.}
Methods for artistic stylization of Gaussian scenes transfer the appearance of a reference through feature and distribution matching~\cite{liu2024stylegaussian,rw_sgsst,rw_stylizedgs,rw_abcgs,rw_wast3d,rw_capacity}, diffusion-based control~\cite{wynn2025morpheus,rw_fantasystyle,rw_diffstyle3d,rw_tunestyle}, and feed-forward or multimodal stylization~\cite{liu2026stylos,kaleta2026anystyle,rw_styl3r,rw_clipgaussian,rw_a3gs}. Photorealistic style and texture transfer methods modify scene appearance while preserving its content~\cite{rw_fpgs,rw_regs,rw_gt2gs}. Methods for lighting modification model or manipulate illumination~\cite{liang2024gsir,rw_relightable,rw_gigs,rw_gs3,rw_lightswitch,rw_luxremix}, while methods for environmental changes introduce weather effects~\cite{qian2026weatheredit,rw_weathercity,rw_letitsnow}. These methods differ in how they specify target appearance and maintain multi-view consistency.

\noindent\textbf{Generative Gaussian Scene Editing.}
Instruction-guided image editing~\cite{brooks2023instructpix2pix,wu2025qwenimage} and reference-guided style transfer~\cite{chung2024styleid} enable appearance changes specified by text or reference images. Building on instruction-driven radiance-field editing~\cite{haque2023instructnerf2nerf}, generative Gaussian editors use image priors to apply user-specified edits to 3D scenes.
These methods incorporate edits into the Gaussian representation through multi-view optimization~\cite{chen2024gaussianeditor,chen2024dge,wu2024gaussctrl,lee2025editsplat,rw_vcedit}, progressive or score-based refinement~\cite{kim2025dreamcatalyst,chen2024proedit,rw_dacapo}, and region-aware propagation~\cite{rw_tip,rw_intergs,rw_regional,rw_pro3d}. Learned editors~\cite{liu2026edit3r,rw_mllmsplat,rw_variation,rw_splatpainter} and planning-based frameworks~\cite{rw_age,rw_realm} broaden the range of supported edits. Omni-3DEdit synthesizes paired multi-view edits for supervision~\cite{rw_omni3dedit}, whereas RL3DEdit uses rewards for 3D consistency~\cite{rw_rl3dedit}. 
In S2S3D, an image editor specifies the target appearance in sparse anchor views, while a video model fine-tuned only on unedited real-world videos propagates it across views.

\noindent\textbf{Video Generative Priors for 3D Scenes.}
Video generation models~\cite{wan2025wan} provide priors for synthesizing coherent observations across viewpoints. View synthesis and reconstruction methods use geometry to guide video generation beyond the input views~\cite{yu2024viewcrafter,liu2024reconx}. Video priors also support inverse and forward rendering~\cite{liang2025diffusionrenderer}, lighting modification~\cite{xing2026gr3en}, and multi-view editing~\cite{zhang2026vdfe, zhao2025tinker}. GenCeption demonstrates that video generative priors can also transfer to diverse perception tasks~\cite{rw_genception}. 
For scene-to-scene translation, S2S3D uses geometry-conditioned video propagation to extend edits from sparse anchors across viewpoints and fits the generated views to a renderable 3D Gaussian scene.

\section{Method}

Given a reconstructed 3D Gaussian Splatting scene $\mathcal{G}_0=(\mathbf{g}_0, \mathbf{c}_0)$ and a target text prompt or reference images, we aim to lift sparse 2D edits into a translated 3D scene $\mathcal{G}^*=(\mathbf{g}^*, \mathbf{c}^*)$ that reflects the target appearance across viewpoints. Here $\mathbf{g}_0$ denotes the Gaussian geometry parameters (positions, scales, rotations, and opacities), and $\mathbf{c}_0$ denotes the spherical harmonic color coefficients.

\noindent\textbf{Formulation.}
We decouple specifying an edit in 2D from propagating it in 3D, as shown in Fig.~\ref{fig:method_overview}. Decolorizing the source 3DGS removes its original textures and baked lighting. Fitting sparse edited anchors to this scene with fixed geometry $\mathbf{g}_0$ then yields a partially colored scene, casting edit propagation as geometry-conditioned video completion. Because different target styles, materials, and lighting conditions share the same multi-view continuity as real scenes under this setup, a video model fine-tuned for self-supervised view completion on unedited videos can serve as a general edit propagator. Based on this idea, our pipeline initializes a decolorized 3DGS from sparse edits (Sec.~\ref{sec:sparse_editing}), learns a video propagation prior (Sec.~\ref{sec:video_prior}), propagates appearance along $\{\boldsymbol{\pi}_t\}_{t=1}^{T}$ with the 3D scene in the loop (Sec.~\ref{sec:edit_propagation}), and fits $\mathcal{G}^*$ to the completed video $\mathcal{V}=\{\mathbf{V}_t\}_{t=1}^{T}$ via adaptive Gaussian baking (Sec.~\ref{sec:final_gaussian_baking}).

\subsection{Sparse Edit Initialization}
\label{sec:sparse_editing}

We use an off-the-shelf 2D image editor to translate $K$ sparse views sampled at indices $\{t_k\}_{k=1}^{K}$ along $\{\boldsymbol{\pi}_t\}_{t=1}^{T}$, using captured photos when available and renderings of $\mathcal{G}_0$ otherwise. We tile the $K$ views onto one canvas for joint editing and split the output along the image borders, forming the anchor set $\mathcal{A}=\{\mathbf{A}_k\}_{k=1}^{K}$ at cameras $\{\boldsymbol{\pi}_{t_k}\}_{k=1}^{K}$.

If we fit $\mathcal{A}$ directly to $\mathcal{G}_0$, source textures and baked lighting remain in unobserved regions and interfere with cross-domain propagation. Instead, we reset the color parameters of $\mathcal{G}_0$ to neutral gray, keep the geometry $\mathbf{g}_0$ fixed, and fit view-independent diffuse colors $\mathbf{c}$ to $\mathcal{A}$:
\begin{equation}
\min_{\mathbf{c}}\;\sum_{k=1}^{K} \ell\bigl(\mathbf{I}(\mathbf{g}_0, \mathbf{c}, \boldsymbol{\pi}_{t_k}),\, \mathbf{A}_k\bigr),
\label{eq:anchor_fit}
\end{equation}
where $\mathbf{I}(\mathbf{g}, \mathbf{c}, \boldsymbol{\pi})$ denotes the image rendered from camera $\boldsymbol{\pi}$, and $\ell$ combines $\ell_1$ and SSIM losses~\cite{kerbl2023gaussians}. Renderings of this initialized 3DGS retain the scene geometry $\mathbf{g}_0$ while unobserved surfaces remain gray for propagation.

\subsection{Generative Video Propagation Prior}
\label{sec:video_prior}

With appearance propagation cast as partial-to-complete view synthesis, we can train our video propagator without paired editing data. Specifically, we fine-tune a pretrained video generator on unedited real-world videos via self-supervised view completion.

\noindent\textbf{Trajectory and Conditions.} Each video follows a smooth trajectory $\{\boldsymbol{\pi}_t\}_{t=1}^{T}$ obtained by smoothing capture poses or planning a scene-covering path. For each training clip, we sample sparse unedited frames as anchors $\mathcal{A}$, fit diffuse colors on the decolorized 3DGS with fixed geometry $\mathbf{g}_0$ via Eq.~\eqref{eq:anchor_fit}, and render along the clip's cameras to obtain partial renderings $\mathbf{I}'$. We pair $\mathbf{I}'$ with per-view depth $\mathbf{D}$ (Sec.~\ref{sec:edit_propagation}) and a text prompt $y$. The video VAE encodes $\mathbf{I}'$, $\mathbf{D}$, and $\mathcal{A}$, whose latents are concatenated with text and noisy target video tokens for joint self-attention.

\noindent\textbf{Objective.} Let $\mathbf{z}$ denote the clean target video latent and $\boldsymbol{\epsilon}\sim\mathcal{N}(\mathbf{0}, \mathbf{I})$ denote Gaussian noise. Given timestep $\tau\in[0,1]$ and $\mathbf{z}_\tau = \tau\mathbf{z} + (1-\tau)\boldsymbol{\epsilon}$, the velocity network $\mathbf{v}_\theta$ is trained with the flow-matching objective on target video tokens:
\begin{equation}
\mathcal{L}_{\mathrm{FM}} = \mathbb{E}_{\mathbf{z},\boldsymbol{\epsilon},\tau}\bigl\|\mathbf{v}_\theta(\mathbf{z}_\tau, \tau;\, \mathbf{I}', \mathbf{D}, \mathcal{A}, y) - (\mathbf{z} - \boldsymbol{\epsilon})\bigr\|_2^2.
\label{eq:flow_training}
\end{equation}
Once trained to propagate partial surface colors across views, the same model generalizes to unseen edits at test time without retraining: we supply edited anchors $\mathcal{A}$ in place of unedited ones to propagate diverse 2D edits.

\noindent\textbf{Distillation for Fast Sampling.}
When generating multiple clips along long camera trajectories, multi-step sampling dominates the runtime. To accelerate inference, we distill $\mathbf{v}_\theta$ into a few-step student using Parallel Decoding Distillation~\cite{shaul2026pdd}. The student uses parallel output heads to regress the teacher's interval velocity $\mathbf{u}_\theta$ along student rollouts:
\begin{equation}
\mathcal{L}_{\mathrm{PDD}} = \mathbb{E}\bigl\|\bar{\mathbf{u}} - \operatorname{sg}[\mathbf{u}_\theta]\bigr\|_2^2,
\label{eq:pdd_loss}
\end{equation}
where $\bar{\mathbf{u}}$ is the student's predicted interval velocity and $\operatorname{sg}[\cdot]$ denotes the stop-gradient operator. This reduces the number of sampling steps while preserving generation quality.

\subsection{3D-in-the-Loop Propagation}
\label{sec:edit_propagation}

Over multi-clip trajectories, we place the intermediate 3DGS in the generation loop to maintain multi-view consistency across clips. Keeping the geometry $\mathbf{g}_0$ fixed provides a stable 3D structure: between clips, we update the Gaussian colors with newly generated views and re-render the scene to condition the next clip.

Starting from the anchor-initialized 3DGS, we generate overlapping clips $j=1,\dots,J$ along $\{\boldsymbol{\pi}_t\}_{t=1}^{T}$ and maintain a cumulative supervision set $\mathcal{S}$ initialized as $\mathcal{A}$. Before generating clip $j$, we render the current 3DGS to obtain $\mathbf{I}'$. For $j>1$, we replace the overlapping prefix of $\mathbf{I}'$ with the frames generated in clip $j-1$ prior to VAE encoding for local temporal continuity. At inference, depth $\mathbf{D}$ is rendered from $\mathcal{G}_0$ when its geometry is reliable, or estimated from the unedited RGB video~\cite{chen2025videodepthanything} otherwise (see Secs.~A and~D). After each clip, we add its non-overlapping generated frames to $\mathcal{S}$ and update $\mathbf{c}$ using the fitting objective in Eq.~\eqref{eq:anchor_fit}, with the supervision views replaced by $\mathcal{S}$. Retaining $\mathcal{A}$ in $\mathcal{S}$ preserves the anchor edits, while re-rendering propagates the accumulated 3D colors to subsequent clips until we obtain the full video $\mathcal{V}=\{\mathbf{V}_t\}_{t=1}^{T}$.

\subsection{Adaptive Gaussian Baking}
\label{sec:final_gaussian_baking}

When lifting new 2D edits to 3D, keeping $\mathbf{g}_0$ frozen can limit how well the scene fits edited contours and fine textures in $\mathcal{V}$. We therefore restart from the decolorized input 3DGS (with initial geometry $\mathbf{g}_0$ and neutral-gray colors), unlock all parameters, and jointly optimize geometry $\mathbf{g}$ and full-order SH colors $\mathbf{c}$ with densification and pruning~\cite{kerbl2023gaussians}:
\begin{equation}
(\mathbf{g}^*, \mathbf{c}^*) = \arg\min_{\mathbf{g},\mathbf{c}}\;\frac{1}{T}\sum_{t=1}^{T} \ell\bigl(\mathbf{I}(\mathbf{g}, \mathbf{c}, \boldsymbol{\pi}_t),\, \mathbf{V}_t\bigr).
\label{eq:final_baking}
\end{equation}
Starting from $\mathbf{g}_0$ and using $\mathcal{V}$ alone for supervision, this optimization helps preserve scene structure while allowing Gaussians to be densified, pruned, and repositioned to fit the generated observations, integrating $\mathcal{V}$ into a sharp, view-consistent scene $\mathcal{G}^*$ (see Sec.~\ref{sec:baking_analysis}).

\section{Experiments}
\label{sec:experiments}

\suppressfloats[t]
\begin{table}[t]
    \centering
\fontencoding{OT1}\selectfont
\caption{\textbf{Artistic Stylization.}
We compare methods on four scenes and 50 reference styles. CFSD measures content structure preservation.
$\mathrm{LPIPS}$ compares edited and source images at the same viewpoint. \reflectbox{F}LIP and MEt3R assess multi-view consistency.
Best and second-best results are bold and underlined, respectively.}
\label{tab:artistic_stylization}
\footnotesize
\setlength{\tabcolsep}{1.5pt}
\renewcommand{\arraystretch}{1.08}
\resizebox{\linewidth}{!}{%
\begin{tabular}{@{}ll|ccc|cc@{}}
\toprule
\multirow{2}{*}{\textbf{Scene}} & \multirow{2}{*}{\textbf{Method}} & \multicolumn{3}{c|}{\textbf{Style and Content}} & \multicolumn{2}{c}{\textbf{Consistency}} \\
 & & ArtFID$\downarrow$ & \begingroup\setbox0=\hbox{$\mathrm{LPIPS}_{\mathrm{c}}\downarrow$}\makebox[\wd0][c]{$\mathrm{LPIPS}\downarrow$}\endgroup & CFSD$\downarrow$ & \reflectbox{F}LIP$\downarrow$ & MEt3R$\downarrow$ \\
\midrule\midrule
\multirow{3}{*}{Train} & AnyStyle~\cite{kaleta2026anystyle} & 39.01 & \underline{0.770} & 0.255 & 0.176 & 0.179 \\
 & Stylos~\cite{liu2026stylos} & \underline{38.44} & 0.835 & \underline{0.214} & \underline{0.145} & \underline{0.157} \\
 & \textbf{Ours} & \textbf{35.52} & \textbf{0.534} & \textbf{0.195} & \textbf{0.083} & \textbf{0.089} \\

\midrule
\multirow{3}{*}{Truck} & AnyStyle~\cite{kaleta2026anystyle} & 29.08 & \underline{0.686} & 0.111 & 0.107 & 0.122 \\
 & Stylos~\cite{liu2026stylos} & \underline{28.77} & 0.742 & \underline{0.081} & \underline{0.083} & \underline{0.116} \\
 & \textbf{Ours} & \textbf{28.63} & \textbf{0.468} & \textbf{0.079} & \textbf{0.077} & \textbf{0.071} \\

\midrule
\multirow{3}{*}{M60} & AnyStyle~\cite{kaleta2026anystyle} & \textbf{27.66} & \underline{0.690} & 0.132 & 0.133 & 0.160 \\
 & Stylos~\cite{liu2026stylos} & 29.68 & 0.715 & \underline{0.088} & \underline{0.101} & \underline{0.137} \\
 & \textbf{Ours} & \underline{28.89} & \textbf{0.543} & \textbf{0.070} & \textbf{0.082} & \textbf{0.096} \\

\midrule
\multirow{3}{*}{Garden} & AnyStyle~\cite{kaleta2026anystyle} & 33.83 & \underline{0.691} & 0.114 & \textbf{0.071} & 0.095 \\
 & Stylos~\cite{liu2026stylos} & \textbf{32.58} & 0.749 & \underline{0.076} & 0.077 & \underline{0.089} \\
 & \textbf{Ours} & \underline{33.59} & \textbf{0.465} & \textbf{0.063} & \underline{0.072} & \textbf{0.064} \\

\bottomrule
\end{tabular}
}

\end{table}
\begin{figure}[t]
\begingroup
\centering
    \includegraphics[width=\linewidth]{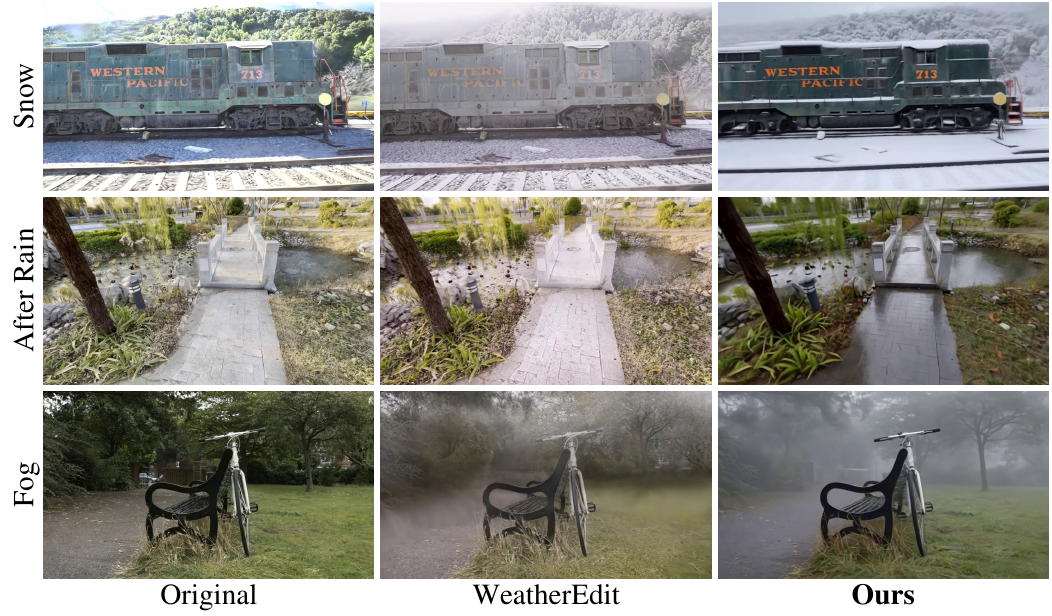}
    \captionof{figure}{\textbf{Environmental Changes: Snow, After Rain and Fog.}
    We compare S2S3D with WeatherEdit~\cite{qian2026weatheredit} under three conditions.}
    \label{fig:environment_snow_rain_fog}
\par\endgroup
\medskip
\begingroup
\centering
    \includegraphics[width=\linewidth]{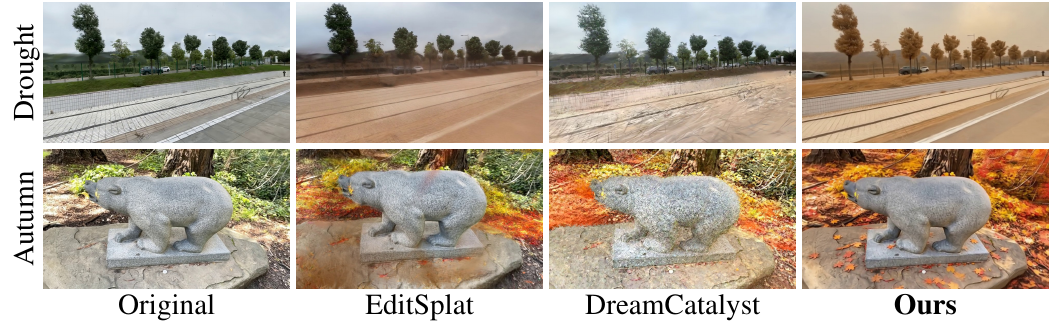}
    \captionof{figure}{\textbf{Environmental Changes: Drought and Autumn.}
    We compare S2S3D with EditSplat~\cite{lee2025editsplat} and DreamCatalyst~\cite{kim2025dreamcatalyst} on drought and autumn edits.}
    \label{fig:environment_fall_drought}
\par\endgroup
\end{figure}

\subsection{Dataset Preparation}
\label{sec:dataset_preparation}

Refer to supplementary Sec.~A for further details on training samples, conditioning, and evaluation scenes, and Sec.~B for augmentation settings.

\noindent\textbf{Training Samples.}
We construct about 100k samples from unedited DL3DV videos and their 3DGS reconstructions~\cite{ling2024dl3dv}, with about 9k training and 1k test scenes. Each training sample includes a 124-frame clip and typically uses 1--4 original images as anchors, with more anchors in a minority of samples. Starting from a gray 3DGS, we fit colors to the anchors with fixed geometry and render along the clip's trajectory, using the original clip as supervision.

\noindent\textbf{Training Conditions and Augmentation.}
We use 3DGS-rendered depth or aligned Video Depth Anything~\cite{chen2025videodepthanything} estimates with equal probability, and Qwen3-VL~\cite{bai2025qwen3vl} scene descriptions as text conditions. With 50\% probability, we replace the rendering prefix with corresponding original frames perturbed by Gaussian noise to mimic the generated overlap frames used during inference.

\noindent\textbf{Evaluation Scenes.}
We prepare renderings and depth conditions for scenes from Tanks and Temples~\cite{knapitsch2017tanks}, Mip-NeRF 360~\cite{barron2022mipnerf360}, DL3DV~\cite{ling2024dl3dv}, ScanNet++~\cite{yeshwanth2023scannetpp}, InteriorGS~\cite{miao2026physicallyexecutable}, and Instruct-NeRF2NeRF~\cite{haque2023instructnerf2nerf}. For indoor lighting modification, we use 20 rooms generated with Infinigen Indoors~\cite{raistrick2024infinigenindoors} and construct per-frame ground truth at matched viewpoints for four target lighting states.

\subsection{Experimental Settings}
\label{sec:experimental_settings}

Supplementary Sec.~B details training, distillation, inference, Gaussian fitting, and baselines, while Sec.~D reports quality and speed comparisons between the teacher and student, as well as per-stage runtime and peak GPU memory.

\noindent\textbf{Model Training and Distillation.}
We fine-tune MiniMax-H3 Base Ref2VA~\cite{minimax2026h3} on unedited DL3DV~\cite{ling2024dl3dv} clips of 124 frames at $960\times544$. Both stages freeze the backbone and use AdamW with a global batch size of 32 on 32 NVIDIA A100 GPUs. We train rank-32 LoRA adapters for 2,000 steps at a learning rate of $10^{-4}$. We then use Parallel Decoding Distillation (PDD)~\cite{shaul2026pdd} to train rank-64 LoRA adapters and 32 parallel output heads for 400 steps, with learning rates of $10^{-4}$ and $10^{-5}$, respectively. The student generates frames at $4.2\times$ the teacher's speed with similar quality.

\begin{figure*}[t]
\begin{minipage}[t]{\columnwidth}
\vspace{0pt}
\begingroup
\captionsetup{type=table}
\centering
\fontencoding{OT1}\selectfont
\caption{\textbf{Interior Redesign.}
We compare methods on ScanNet++~\cite{yeshwanth2023scannetpp} and InteriorGS~\cite{miao2026physicallyexecutable} under text and reference-image guidance.
CLIP-T measures alignment with the target text in the text-guided setting, and CLIP-I measures alignment with the style reference in the reference-image-guided setting.}
\label{tab:interior_redesign}
\footnotesize
\setlength{\tabcolsep}{1.5pt}
\renewcommand{\arraystretch}{1.08}
\resizebox{\linewidth}{!}{%
\begin{tabular}{@{}l@{\hspace{8pt}}l|cccc@{}}
\toprule
\textbf{Dataset} & \textbf{Method}
& \textbf{\boldmath CLIP-T / I$\uparrow$}
& \textbf{\boldmath AbsRel$\downarrow$}
& \textbf{\boldmath Aesthetic$\uparrow$}
& \textbf{\boldmath MEt3R$\downarrow$} \\
\midrule\midrule
\multicolumn{6}{@{}>{\columncolor{black!10}[0pt][0pt]}c@{}}{%
  \textcolor{black}{\textbf{Text-guided}}} \\
\multirow{3}{*}{ScanNet++}
& Edit3r~\cite{liu2026edit3r}
& 0.124 & 73.00 & 4.22 & 0.070 \\
& DreamCatalyst~\cite{kim2025dreamcatalyst}
& \underline{0.130} & \underline{9.35} & \underline{4.80} & \underline{0.028} \\
& \textbf{Ours}
& \textbf{0.176} & \textbf{5.92} & \textbf{4.96} & \textbf{0.023} \\

\midrule
\multirow{3}{*}{InteriorGS}
& Edit3r~\cite{liu2026edit3r}
& 0.150 & 53.28 & 4.44 & 0.047 \\
& DreamCatalyst~\cite{kim2025dreamcatalyst}
& \underline{0.185} & \underline{7.82} & \underline{5.11} & \underline{0.043} \\
& \textbf{Ours}
& \textbf{0.195} & \textbf{6.75} & \textbf{5.17} & \textbf{0.040} \\

\midrule
\multicolumn{6}{@{}>{\columncolor{black!10}[0pt][0pt]}c@{}}{%
  \textcolor{black}{\textbf{Reference-image-guided}}} \\
\multirow{2}{*}{ScanNet++}
& ReStyle3D~\cite{zhu2025restyle3d}
& \underline{0.654} & \underline{10.38} & \underline{4.69} & \underline{0.030} \\
& \textbf{Ours}
& \textbf{0.666} & \textbf{4.59} & \textbf{4.90} & \textbf{0.021} \\

\midrule
\multirow{2}{*}{InteriorGS}
& ReStyle3D~\cite{zhu2025restyle3d}
& \underline{0.712} & \underline{11.38} & \underline{4.62} & \underline{0.041} \\
& \textbf{Ours}
& \textbf{0.714} & \textbf{5.89} & \textbf{5.20} & \textbf{0.037} \\
\bottomrule
\end{tabular}%
}

\par\endgroup
\medskip
\begingroup
\captionsetup{type=table}
\vspace{-0.6em}
\centering
\fontencoding{OT1}\selectfont
\caption{\textbf{Environmental Changes.}
We compare methods on five target states.
WeatherEdit~\cite{qian2026weatheredit} is evaluated on the three states it supports: snow, after rain, and fog.}
\label{tab:environmental_changes}
\footnotesize
\setlength{\tabcolsep}{1.5pt}
\renewcommand{\arraystretch}{1.08}
\resizebox{\linewidth}{!}{%
\begin{tabular}{@{}l|c@{\hspace{30pt}}c@{\hspace{30pt}}cc@{}}
\toprule
\textbf{Method} & \textbf{\boldmath CLIP-T$\uparrow$} & \textbf{\boldmath AbsRel$\downarrow$} & \textbf{\boldmath Aesthetic$\uparrow$} & \textbf{\boldmath MEt3R$\downarrow$} \\
\midrule\midrule
EditSplat~\cite{lee2025editsplat} & \underline{0.178} & 19.55 & \underline{4.74} & 0.075 \\
DreamCatalyst~\cite{kim2025dreamcatalyst} & 0.154 & 17.73 & 4.49 & 0.077 \\
WeatherEdit~\cite{qian2026weatheredit} & 0.156 & \textbf{7.72} & 4.72 & \underline{0.068} \\
\textbf{Ours} & \textbf{0.195} & \underline{9.30} & \textbf{4.81} & \textbf{0.062} \\
\bottomrule
\end{tabular}}

\par\endgroup
\end{minipage}\hfill
\begin{minipage}[t]{\columnwidth}
\vspace{0pt}
\begingroup
\captionsetup{type=table}
\centering
\fontencoding{OT1}\selectfont
\caption{\textbf{Outdoor and Indoor Lighting Modification.}
For outdoor scenes, Qwen3-VL~\cite{bai2025qwen3vl} rates lighting plausibility for the target time of day on a scale of 1 to 5 (VLM Score).
For indoor scenes, we compute metrics against per-frame ground truth for the target lighting state.}
\label{tab:lighting_modification}
\fontsize{7.5}{8.5}\selectfont
\setlength{\tabcolsep}{1.5pt}
\renewcommand{\arraystretch}{1.08}
\begin{tabular*}{\linewidth}{@{\extracolsep{\fill}}p{0.31\linewidth}|cccc@{}}
\toprule
\multirow{2}{*}{\textbf{Method}} & \multicolumn{4}{c}{\textbf{Outdoor lighting modification}} \\
 & CLIP-T$\uparrow$ & AbsRel$\downarrow$ & Aesthetic$\uparrow$ & VLM Score$\uparrow$ \\
\midrule\midrule
EditSplat~\cite{lee2025editsplat} & 0.144 & 8.25 & 4.61 & 1.77 \\
FPGS~\cite{rw_fpgs} & \underline{0.170} & \textbf{5.51} & \underline{4.90} & \underline{2.36} \\
\textbf{Ours} & \textbf{0.180} & \underline{6.37} & \textbf{5.02} & \textbf{3.62} \\
\midrule
\end{tabular*}
\par\nointerlineskip
\begin{tabular*}{\linewidth}{@{\extracolsep{\fill}}p{0.31\linewidth}|ccc@{}}
\multirow{2}{*}{\textbf{Method}} & \multicolumn{3}{c}{\textbf{Indoor lighting modification}} \\
 & PSNR (dB)$\uparrow$ & SSIM$\uparrow$ & LPIPS$\downarrow$ \\
\midrule\midrule
GR3EN~\cite{xing2026gr3en} & \underline{12.67} & \underline{0.574} & \underline{0.447} \\
DiffusionRenderer~\cite{liang2025diffusionrenderer} & \underline{12.67} & 0.556 & 0.454 \\
\textbf{Ours} & \textbf{16.54} & \textbf{0.695} & \textbf{0.398} \\
\bottomrule
\end{tabular*}

\par\endgroup
\medskip
\begingroup
\captionsetup{type=table}
\centering
\fontencoding{OT1}\selectfont
\caption{\textbf{User Study.}
For each task and criterion, we report S2S3D's pairwise preference rates as [minimum, maximum] across baselines.
A vote favors S2S3D if the participant ranks it above the baseline or selects it in a two-method comparison.}
\label{tab:user_study}
\footnotesize
\renewcommand{\arraystretch}{1.08}
\begin{tabular*}{\linewidth}{@{\extracolsep{\fill}}l|cc@{}}
\toprule
\textbf{Task} & \textbf{Visual Quality} $\uparrow$ & \textbf{View Consistency} $\uparrow$ \\
\midrule\midrule
Artistic Stylization    & $[83.3\%,\,85.0\%]$   & $[89.2\%,\,91.7\%]$   \\
Interior Redesign       & $[88.3\%,\,96.7\%]$   & $[81.7\%,\,95.0\%]$   \\
Environmental Changes  & $[87.0\%,\,96.7\%]$   & $[86.7\%,\,93.3\%]$   \\
Lighting Modification  & $[90.0\%,\,93.3\%]$   & $[88.3\%,\,90.0\%]$   \\
\bottomrule
\end{tabular*}

\par\endgroup
\end{minipage}
\end{figure*}

\begin{figure*}[t]
\begin{minipage}[t]{\columnwidth}
\vspace{0pt}
\begingroup
\centering
    \fontencoding{OT1}\selectfont
    \captionof{table}{\textbf{Video Completion Ablations.}
    On 10 DL3DV test scenes, we uniformly sample four unedited anchor images along each camera trajectory and compute PSNR, SSIM, and LPIPS between generated video frames and the original frames at the same camera viewpoints. \ding{51}/\ding{55} denote enabled/disabled components.}
    \label{tab:video_generation_ablation}
    \footnotesize
    \setlength{\tabcolsep}{4pt}
    \renewcommand{\arraystretch}{1.08}
    \begin{tabular}{@{}cc|ccc@{}}
        \toprule
        \multirow{2}{*}{\textbf{Finetuning}} & \textbf{3D-in-the-Loop} & \multirow{2}{*}{PSNR (dB)$\uparrow$} & \multirow{2}{*}{SSIM$\uparrow$} & \multirow{2}{*}{LPIPS$\downarrow$} \\
        & \textbf{Updates} & & & \\
        \midrule\midrule
        \ding{55} & \ding{51} & 12.35 & 0.375 & 0.635 \\
        \ding{51} & \ding{55} & 19.98 & 0.618 & 0.403 \\
        \ding{51} & \ding{51} & \textbf{21.32} & \textbf{0.668} & \textbf{0.375} \\
        \bottomrule
    \end{tabular}
\par\endgroup
\medskip
\begingroup
\centering
    \includegraphics[width=\linewidth]{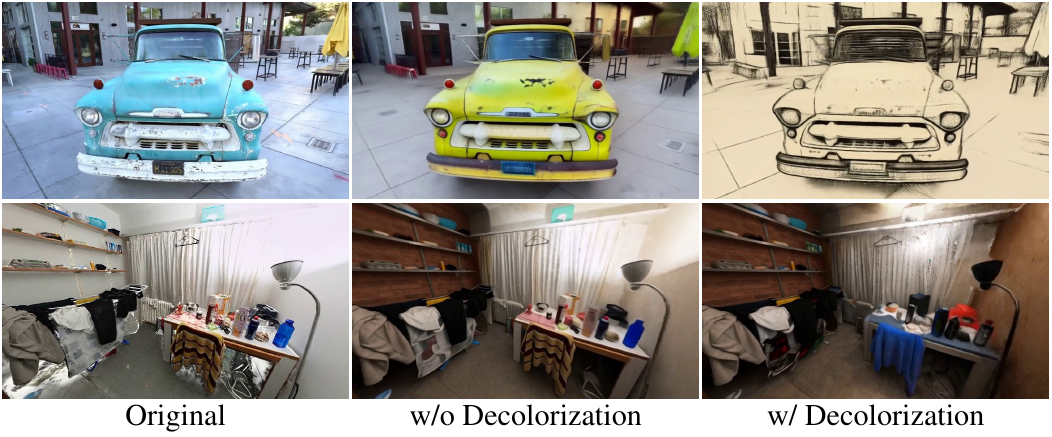}
    \captionof{figure}{\textbf{Effect of Source Scene Decolorization.}
    We compare final 3DGS renderings with and without decolorizing the source 3DGS before anchor fitting, for Truck line-drawing stylization (top) and ScanNet++ industrial-style redesign (bottom).}
    \label{fig:decolorization_ablation}
\par\endgroup
\end{minipage}\hfill
\begin{minipage}[t]{\columnwidth}
\vspace{0pt}
\begingroup
\centering
    \includegraphics[width=\linewidth]{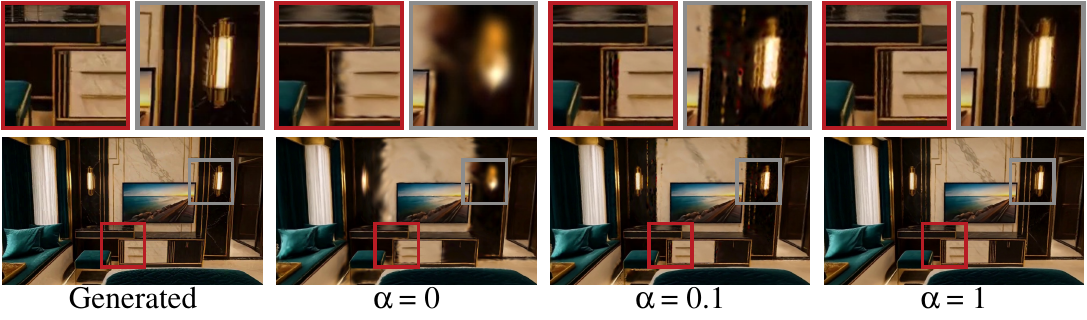}
    \captionof{figure}{\textbf{Qualitative Effect of Gaussian Baking.}
    We compare renderings of the same interior redesign at different values of $\alpha$ against the generated video frame, highlighting differences in texture and contour preservation.}
    \label{fig:baking_ablation_zoom}
\par\endgroup
\medskip
\begingroup
\centering
\vspace{0.2em}
    \includegraphics[width=\linewidth]{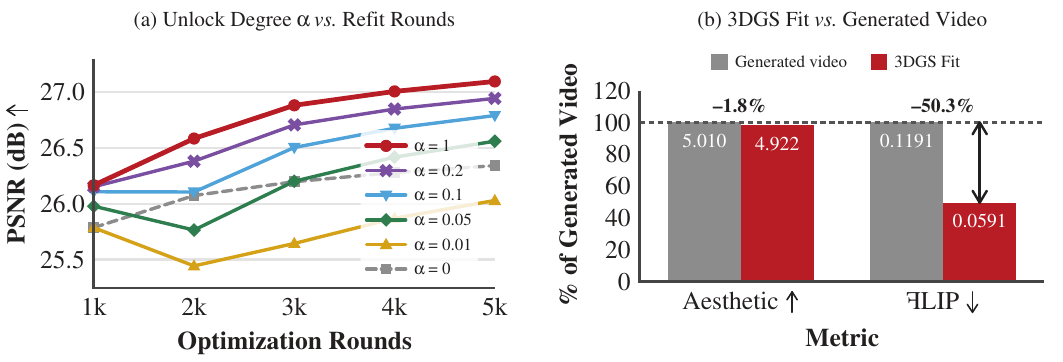}
    \captionof{figure}{\textbf{Gaussian Baking Analysis.}
    (a) PSNR against generated views over fitting iterations for different values of $\alpha$. At $\alpha=0$, we optimize only colour. At $\alpha=1$, we optimize all Gaussian parameters.
    (b) Aesthetic and \reflectbox{F}LIP before and after baking. Bar heights are normalized to the generated video scores (100\%), and labels report absolute values.}
    \label{fig:unlock_tradeoff}
\par\endgroup
\end{minipage}
\end{figure*}

\noindent\textbf{Video Inference.}
In most experiments, we uniformly sample four views along the camera trajectory, including the first frame, and jointly edit them with GPT Image 2.5~\cite{openai2026images25} under text or reference-image guidance. The student generates 124-frame clips at $960\times544$ with 8 function evaluations and a 34-frame overlap between consecutive clips.

\noindent\textbf{Gaussian Fitting.}
We run 1,500 iterations for anchor initialization and each generated clip. For final baking, we restart from the decolorized input 3DGS and optimize all Gaussian parameters for 3,000 iterations with four views per iteration and adaptive densification and pruning~\cite{kerbl2023gaussians}.

\noindent\textbf{Baselines.}
For each task, we select strong baselines with open-source code and pretrained weights. We compare with AnyStyle~\cite{kaleta2026anystyle} and Stylos~\cite{liu2026stylos} for artistic stylization, Edit3r~\cite{liu2026edit3r} and DreamCatalyst~\cite{kim2025dreamcatalyst} for text-guided interior redesign, and ReStyle3D~\cite{zhu2025restyle3d} for reference-image-guided interior redesign. For environmental changes, we compare with EditSplat~\cite{lee2025editsplat}, DreamCatalyst, and WeatherEdit~\cite{qian2026weatheredit}. WeatherEdit supports snow, after rain, and fog. For lighting modification, we compare with EditSplat and FPGS~\cite{rw_fpgs} outdoors and GR3EN~\cite{xing2026gr3en} and DiffusionRenderer~\cite{liang2025diffusionrenderer} indoors. We use each baseline's supported inputs and compare final 3DGS renderings at shared viewpoints.

\subsection{Evaluation Protocol}
\label{sec:evaluation_protocol}

Task-specific protocols, metric computation, and aggregation are described in more detail in supplementary Sec.~C.

\noindent\textbf{Evaluation Settings.}
We evaluate artistic stylization on four scenes with 50 reference styles each. For interior redesign, we evaluate 40 rooms with four target styles per guidance setting (text or reference image). Environmental changes cover ten scenes and five target states. For lighting modification, we evaluate 20 outdoor and 20 indoor scenes, each under four target lighting conditions. For task comparisons, we use a common evaluation protocol within each task and compute metrics on renderings of the final 3DGS scenes. These evaluation viewpoints are held out from anchor editing, video generation, and Gaussian fitting. We evaluate WeatherEdit~\cite{qian2026weatheredit} on snow, after rain, and fog.

\noindent\textbf{Edit Quality.}
For artistic stylization, ArtFID~\cite{wright2022artfid} assesses style matching and content preservation. CLIP-T~\cite{radford2021clip} measures alignment with the target text for text-guided interior redesign, environmental changes, and outdoor lighting modification. CLIP-I measures alignment with the reference image for image-guided interior redesign. We report Aesthetic~\cite{schuhmann2022aesthetic} for these tasks and use VLM Score to assess lighting plausibility at the target time of day outdoors. For indoor relighting, we compare against per-frame ground truth using PSNR, SSIM~\cite{wang2004ssim}, and LPIPS (VGG)~\cite{zhang2018perceptual}.

\noindent\textbf{Structure and Multi-view Consistency.}
For artistic stylization, LPIPS~\cite{zhang2018perceptual} and CFSD~\cite{chung2024styleid} assess preservation of source content at the same viewpoint, while flow-aligned \reflectbox{F}LIP~\cite{andersson2020flip} and MEt3R~\cite{asim2025met3r}, which compares geometrically aligned features, assess multi-view consistency. For interior redesign, environmental changes, and outdoor lighting modification, we compute AbsRel(\%) on aligned inverse depth to assess structural preservation. We likewise use MEt3R to assess multi-view consistency for interior redesign and environmental changes.

\subsection{Results and Comparisons}
\label{sec:results_and_comparisons}

We compare S2S3D against task-specific baselines across four tasks. See supplementary Sec.~D and the accompanying comparison videos for additional qualitative results.

\noindent\textbf{Artistic Stylization.}
Fig.~\ref{fig:artistic_main} shows multi-view stylization results for two reference styles. In Tab.~\ref{tab:artistic_stylization}, S2S3D achieves the lowest LPIPS, CFSD, and MEt3R on all four scenes and the lowest \reflectbox{F}LIP on Train, Truck, and M60. It achieves the lowest ArtFID on Train and Truck.

\noindent\textbf{Interior Redesign.}
Figs.~\ref{fig:interior_redesign_text} and~\ref{fig:interior_redesign_image} show how S2S3D changes interior styles under text or reference-image guidance while preserving room layouts. In Tab.~\ref{tab:interior_redesign}, for text-guided redesign, S2S3D achieves the best CLIP-T, Aesthetic, AbsRel, and MEt3R on both datasets. For reference-image-guided redesign, S2S3D achieves CLIP-I comparable to ReStyle3D~\cite{zhu2025restyle3d} and improves on its AbsRel, Aesthetic, and MEt3R on both datasets.

\noindent\textbf{Environmental Changes.}
Figs.~\ref{fig:environment_snow_rain_fog} and~\ref{fig:environment_fall_drought} show edits across five environmental states. Among methods tested on all five states, S2S3D leads on all four metrics in Tab.~\ref{tab:environmental_changes}.

\noindent\textbf{Lighting Modification.}
Figs.~\ref{fig:lighting_modification_outdoor} and~\ref{fig:lighting_modification_indoor} show outdoor relighting at different times of day and indoor relighting under different lighting conditions. In Tab.~\ref{tab:lighting_modification}, S2S3D achieves the highest outdoor CLIP-T, Aesthetic, and VLM Score, and FPGS~\cite{rw_fpgs} achieves the lowest AbsRel. Against indoor ground truth under the target lighting, S2S3D outperforms both baselines on PSNR, SSIM, and LPIPS. Its PSNR reaches 16.54\,dB, exceeding both baselines by 3.87\,dB.

\subsection{Method Analysis}
\label{sec:baking_analysis}

\noindent\textbf{Video Generation Model.}
We evaluate video model fine-tuning and 3D-in-the-loop updates through video completion from unedited anchors, using the original frames at the same camera viewpoints as ground-truth targets. We compare the pretrained video model before and after fine-tuning on unedited multi-view videos. Both loop variants initialize the 3DGS from the anchors. With the loop enabled, each generated clip updates the 3DGS colors, and we render the updated scene to condition the next clip. Disabling the loop skips these color updates and re-rendering between clips. Tab.~\ref{tab:video_generation_ablation} shows that omitting fine-tuning or disabling the loop lowers PSNR and raises LPIPS, indicating that both components improve completion fidelity. With edited anchors, intermediate 3D updates also improve editing quality and multi-view consistency on the evaluated tasks. Supplementary Sec.~D reports this quantitative ablation and qualitative comparisons for 3D updates and video model fine-tuning.

\noindent\textbf{Gaussian Processing.}
We analyze sparse Gaussian initialization from edited anchors and final baking to 3DGS.

\emph{Sparse Gaussian Initialization.} As described in Sec.~\ref{sec:sparse_editing}, we reset the source Gaussian colors to neutral gray before fitting the edited anchors. Without this reset, the Truck scene still looks photographic and misses the line-drawing style (Fig.~\ref{fig:decolorization_ablation}). In the interior redesign, anchor-covered regions take on the target appearance, while much of the right side retains its original colors and materials. Decolorization reduces the influence of source appearance beyond anchor coverage, allowing the target style to span the scene.

\emph{Gaussian Baking.} We fit the decolorized input 3DGS to the generated video, varying $\alpha$ from color-only fitting ($\alpha=0$) to full optimization ($\alpha=1$). $\alpha$ scales the learning rates of non-SH parameters and the fraction of densification and pruning candidates acted on. We render the fitted 3DGS at the generated video's camera viewpoints and compute PSNR against the corresponding frames to measure fitting fidelity. Full optimization better preserves the contours and textures of the generated views (Fig.~\ref{fig:baking_ablation_zoom}) and achieves the highest PSNR at matched iteration counts, with diminishing gains beyond approximately 3,000 iterations (Fig.~\ref{fig:unlock_tradeoff}(a)). We therefore use 3,000 full optimization steps to balance fitting fidelity and optimization cost. Along the same camera trajectory, we compute Aesthetic and \reflectbox{F}LIP separately for the generated video and the baked 3DGS renderings. After baking, Aesthetic decreases by only 1.8\% and \reflectbox{F}LIP by about 50\%, indicating improved multi-view consistency with largely preserved aesthetic quality (Fig.~\ref{fig:unlock_tradeoff}(b)).

\subsection{User Study}
\label{sec:user_study}

We select 12 scene--target combinations per task (48 in total), each rated by 10 participants. For each case, participants watch videos rendered from each method's final 3DGS along a shared, independent evaluation trajectory and rank them separately for visual quality and multi-view consistency. We derive pairwise preference rates for S2S3D against each baseline from these rankings. Participants favor S2S3D on both criteria in all 12 baseline comparisons (Tab.~\ref{tab:user_study}). See supplementary Secs.~C and~D for the protocol and per-baseline results, respectively.

\section{Conclusion}

We present S2S3D, a unified framework for 3D scene-to-scene translation with video generative priors. S2S3D specifies edits in sparse 2D anchor views and propagates them across viewpoints on a decolorized 3DGS. The video model is fine-tuned solely on unedited scene videos, without paired 3D editing data. The 3DGS accumulates the target appearance during propagation. We jointly fit geometry and appearance to obtain the final renderable scene. S2S3D matches or outperforms specialized baselines on most metrics across all four tasks.
\clearpage

{
    \small
    \bibliographystyle{ieeenat_fullname}
    \bibliography{main}
}

\end{document}